\documentclass{article}
\usepackage{microtype}
\usepackage{graphicx}
\usepackage{booktabs}
\usepackage{multirow}
\usepackage{tcolorbox}
\usepackage[table]{xcolor}
\usepackage{tikz}
\usepackage{hyperref}

\usepackage[preprint]{report}
\renewcommand{\headrulewidth}{0pt}
\usepackage{amsmath}
\usepackage{amssymb}
\usepackage{mathtools}
\usepackage{enumitem}
\definecolor{lightyellow}{RGB}{254,249,243}
\definecolor{acadblue}{RGB}{0,0,123}
\hypersetup{colorlinks=true,linkcolor=acadblue,citecolor=acadblue,urlcolor=acadblue,
  pdftitle={LoopD: Diffusion Drafting for Looped Language Models}}
\DeclareCaptionFont{acadredfont}{\bfseries}
\usepackage{sectsty}
\sectionfont{\sffamily\bfseries}
\subsectionfont{\sffamily\bfseries}
\usepackage[capitalize,noabbrev]{cleveref}
\usepackage{lmodern}
\usepackage{roboto}
\icmltitlerunning{}
\makeatletter
\renewcommand{\paragraph}{\@startsection{paragraph}{4}{\z@}{-0.2ex plus -0.5ex minus -1ex}{-1em}{\sffamily\bfseries}}
\makeatother
\definecolor{full}{HTML}{1F7A52}
\definecolor{draft}{HTML}{EB6834}
\definecolor{aux}{HTML}{6250D6}
\definecolor{cellbg}{HTML}{EFEEEA}
\definecolor{okgreen}{HTML}{006300}

\begin{document}
\makeatletter
\global\icml@noticeprintedtrue
\makeatother

\noindent\includegraphics[height=8mm]{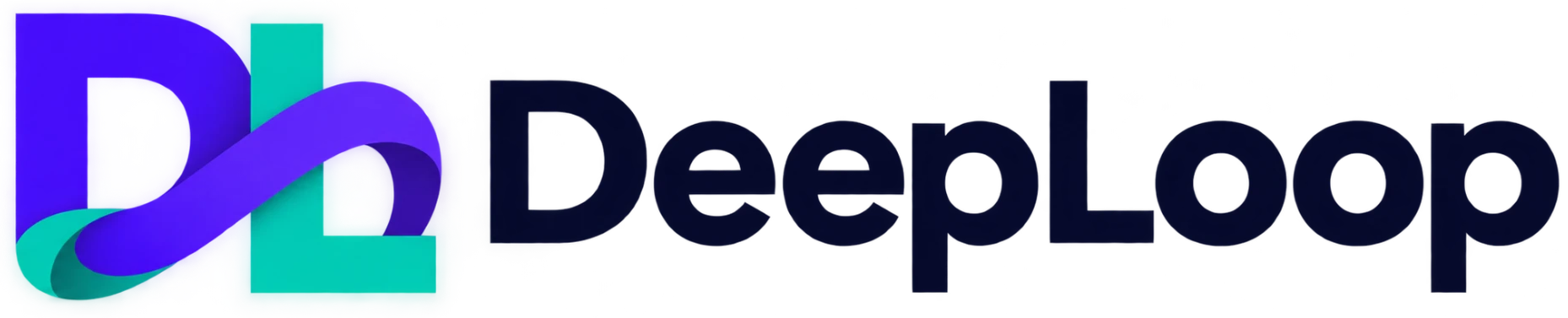}\par
\vspace{2mm}
{\color{black!35}\hrule height 0.6pt}
\vspace{6mm}

\begin{tcolorbox}[colback=lightyellow,colframe=lightyellow,arc=4mm,boxsep=3mm,width=\linewidth]
\vspace{3mm}
\begin{center}
{\sffamily\bfseries\fontsize{17}{20}\selectfont LoopD: Diffusion Drafting for Looped Language Models\par}
\vspace{4mm}
{\sffamily\fontsize{10}{14}\selectfont
\textbf{Wanqi Yang}\textsuperscript{1,2,3}\quad
\textbf{Shiwei Liu}\textsuperscript{1,2,3}\par}
\vspace{2mm}
{\fontsize{9}{12}\selectfont\color{black!80}
\textsuperscript{1}Max Planck Institute for Intelligent Systems\quad
\textsuperscript{2}ELLIS Institute T\"ubingen\quad
\textsuperscript{3}T\"ubingen AI Center\quad}
\end{center}
\vspace{3mm}

Looped Transformers achieve strong performance with compact parameter sizes by repeatedly applying a shared stack of Transformer blocks across recurrent depths. However, they incur higher decoding latency than standard Transformers of comparable parameter size, because every token must pass through all recurrent depths in sequence and the shared weights are accessed again at each depth. Recent pipelined self-speculative decoding methods reduce this latency by drafting tokens from early recurrent states and advancing tokens at different depths in the same batch, but they do not fully exploit shallow loops to draft multiple tokens in parallel, and still spend sequential steps on drafting that could overlap with verification. We therefore present LoopD, a self-speculative decoding framework in which a single shallow loop of the target model, adapted with lightweight low-rank parameters, serves as a diffusion drafter that proposes a block of future tokens in parallel. To keep drafting off the critical path, we embed it in a token-tree scheduler: each block is drafted in the same forward step that advances earlier tokens at deeper recurrent depths, and early-exit predictions from shallow loops are kept as fallback branches, so drafting costs no sequential step and a rejected draft need not stall the pipeline. Under greedy decoding on Ouro-1.4B across five reasoning and coding benchmarks, LoopD achieves up to 5.76$\times$ decoding speedup over autoregressive decoding with bitwise-identical outputs, outperforming LoopSpec and LoopAhead on every benchmark, and reduces the number of sequential recurrence steps per token by up to 8.7$\times$.

\vspace{0.2cm}

\end{tcolorbox}

\section{Introduction}

Additional computational depth can improve Transformers when the architecture makes effective use of the extra layers~\citep{sun2026curse,depthbench2026}. Looped Transformers decouple this depth from parameter count: a model with $L$ distinct layers applied $R$ times reaches an effective depth of $L\cdot R$ layers while storing the parameters of only $L$~\citep{geiping2026scaling,zhu2025scaling,he2026looping}. This makes them attractive for memory-constrained deployment, but the additional depth comes at a cost during inference. In autoregressive decoding, every token requires $R$ sequential passes over the shared stack, each of which also caches its own keys and values~\citep{yang2026flashloop}, and the next token cannot begin its first loop until the current token completes its last. Since small-batch decoding is memory-bandwidth-bound and every pass streams the full set of shared weights from memory, a looped model decodes roughly as slowly as a non-looped model $R$ times deeper~\citep{cho2026loopspec}.

\begin{figure}[t]
\centering
\def\cw{0.56}\def\rh{0.32}
\newcommand{\bars}[5]{
  \pgfmathsetmacro{\bw}{(#2-0.10)/#4}
  \pgfmathsetmacro{\yy}{#3}
  \foreach \i in {1,...,#4}{
    \pgfmathsetmacro{\xx}{#1+0.05+(\i-1)*\bw}
    \fill[#5] (\xx+0.010,-\yy-0.055) rectangle (\xx+\bw-0.010,-\yy-\rh+0.055);
  }}
\newcommand{\cell}[4]{\bars{(#1)*\cw}{\cw}{(#2)*\rh}{#3}{#4}}
\newcommand{\panel}[2]{
  \node[anchor=west,font=\footnotesize\bfseries] at (-0.95,0.46) {#1};
  \foreach \r/\name in {#2}{
    \node[anchor=east] at (-0.05,-\r*\rh-\rh/2) {\name};
    \foreach \c in {0,...,7} \fill[cellbg] (\c*\cw+0.012,-\r*\rh-0.012) rectangle (\c*\cw+\cw-0.012,-\r*\rh-\rh+0.012);
  }}
\newcommand{\mk}[2]{\node[okgreen,font=\tiny\bfseries] at (#1*\cw+\cw/2,0.12) {#2};}
\newcommand{\foot}[2]{\node[anchor=north east,text=black!60] at (8*\cw,-#1*\rh-0.02) {#2};}
\resizebox{\linewidth}{!}{%
\begin{tikzpicture}[font=\scriptsize]
  \begin{scope}
    \panel{(a) Autoregressive}{0/loop 4,1/loop 3,2/loop 2,3/loop 1}
    \foreach \c in {0,...,7}{\pgfmathtruncatemacro{\rr}{3-mod(\c,4)}\cell{\c}{\rr}{1}{full}}
    \mk{3}{\checkmark}\mk{7}{\checkmark}
    \foot{4}{8 steps, 2 tokens}
  \end{scope}
  \begin{scope}[xshift=5.95cm]
    \panel{(b) LoopSpec}{0/loop 4,1/loop 3,2/loop 2,3/loop 1}
    \foreach \t in {0,...,7}{\foreach \d in {1,...,4}{
      \pgfmathtruncatemacro{\cc}{\t+\d-1}\pgfmathtruncatemacro{\rr}{4-\d}
      \ifnum\cc<8 \cell{\cc}{\rr}{1}{full}\fi}}
    \foreach \c in {3,...,7}{\mk{\c}{\checkmark}}
    \foot{4}{8 steps, $\le$5 tokens}
  \end{scope}
  \begin{scope}[xshift=11.9cm]
    \panel{(c) LoopAhead}{0/loop 4,1/loop 3,2/loop 2,3/loop 1,4/LAD}
    \foreach \d in {1,...,4}{\pgfmathtruncatemacro{\rr}{4-\d}\cell{\d-1}{\rr}{1}{full}}
    \foreach \b in {1,...,7}{\foreach \d in {1,...,4}{
      \pgfmathtruncatemacro{\cc}{\b+\d-1}\pgfmathtruncatemacro{\rr}{4-\d}
      \ifnum\cc<8 \cell{\cc}{\rr}{3}{full}\fi}}
    \foreach \c in {0,...,7}{\cell{\c}{4}{3}{aux}}
    \mk{3}{\checkmark}\foreach \c in {4,...,7}{\mk{\c}{+3}}
    \foot{5}{8 steps, $\le$13 tokens}
  \end{scope}
  \begin{scope}[yshift=-2.95cm]
    \panel{(d) DFlash}{0/loop 4,1/loop 3,2/loop 2,3/loop 1,4/drafter}
    \cell{0}{0}{1}{full}\mk{0}{\checkmark}
    \cell{1}{4}{5}{aux}
    \cell{2}{3}{5}{full}\cell{3}{2}{5}{full}\cell{4}{1}{5}{full}\cell{5}{0}{5}{full}
    \mk{5}{+5}
    \cell{6}{4}{5}{aux}\cell{7}{3}{5}{full}
    \draw[densely dashed,black!60] (2*\cw-0.02,0.02) rectangle (6*\cw+0.02,-4*\rh-0.02);
    \foot{5}{8 steps, $\le$6 tokens}
  \end{scope}
  \begin{scope}[xshift=5.95cm,yshift=-2.95cm]
    \panel{(e) Floodgates}{0/loop 4,1/loop 3,2/loop 2,3/loop 1,4/draft}
    \cell{0}{0}{1}{full}\mk{0}{\checkmark}
    \cell{1}{4}{5}{draft}
    \cell{2}{3}{5}{full}\cell{3}{2}{5}{full}\cell{4}{1}{5}{full}\cell{5}{0}{5}{full}
    \mk{5}{+5}
    \cell{6}{4}{5}{draft}\cell{7}{3}{5}{full}
    \draw[densely dashed,black!60] (2*\cw-0.02,0.02) rectangle (6*\cw+0.02,-4*\rh-0.02);
    \foot{5}{8 steps, $\le$6 tokens}
  \end{scope}
  \begin{scope}[xshift=11.9cm,yshift=-2.95cm]
    \panel{(f) LoopD}{0/loop 4,1/loop 3,2/loop 2,3/loop 1,4/draft}
    \foreach \d in {1,...,4}{\pgfmathtruncatemacro{\rr}{4-\d}\cell{\d-1}{\rr}{1}{full}}
    \foreach \b in {1,...,7}{\foreach \d in {1,...,4}{
      \pgfmathtruncatemacro{\cc}{\b+\d-1}\pgfmathtruncatemacro{\rr}{4-\d}
      \ifnum\cc<8 \cell{\cc}{\rr}{5}{full}\fi}}
    \foreach \c in {0,...,7}{\cell{\c}{4}{5}{draft}}
    \draw[thick,densely dashed] (3*\cw-0.02,0.02) rectangle (4*\cw+0.02,-5*\rh-0.02);
    \mk{3}{\checkmark}\foreach \c in {4,...,7}{\mk{\c}{+5}}
    \foot{5}{8 steps, $\le$21 tokens}
  \end{scope}
  \node[anchor=north] at (8.25,-5.2) {%
    \tikz\fill[full] (0,0) rectangle (0.22,0.14);~computation of the target model\qquad
    \tikz\fill[draft] (0,0) rectangle (0.22,0.14);~draft from the target's own shallow loop\qquad
    \tikz\fill[aux] (0,0) rectangle (0.22,0.14);~auxiliary draft model};
\end{tikzpicture}}
\caption{Execution schedules on a four-loop model. Each column is one sequential step through the shared stack, and each bar is one token in that step; marks above a column count the tokens committed when all drafts are accepted. (a) Autoregressive decoding commits one token every $R{=}4$ steps. (b) LoopSpec pipelines tokens across depths but drafts one token per step. (c) LoopAhead drafts several tokens per step with an auxiliary draft model. (d) DFlash and (e) Floodgates draft a block at once, but the next block waits until the current one has passed all four loops (dashed). (f) LoopD drafts a block of $k$ tokens (here $k{=}5$) with the target's own shallow loop inside each step (bold dashed), so drafting needs neither an auxiliary model nor a step of its own.}
\label{fig:schedule}
\end{figure}
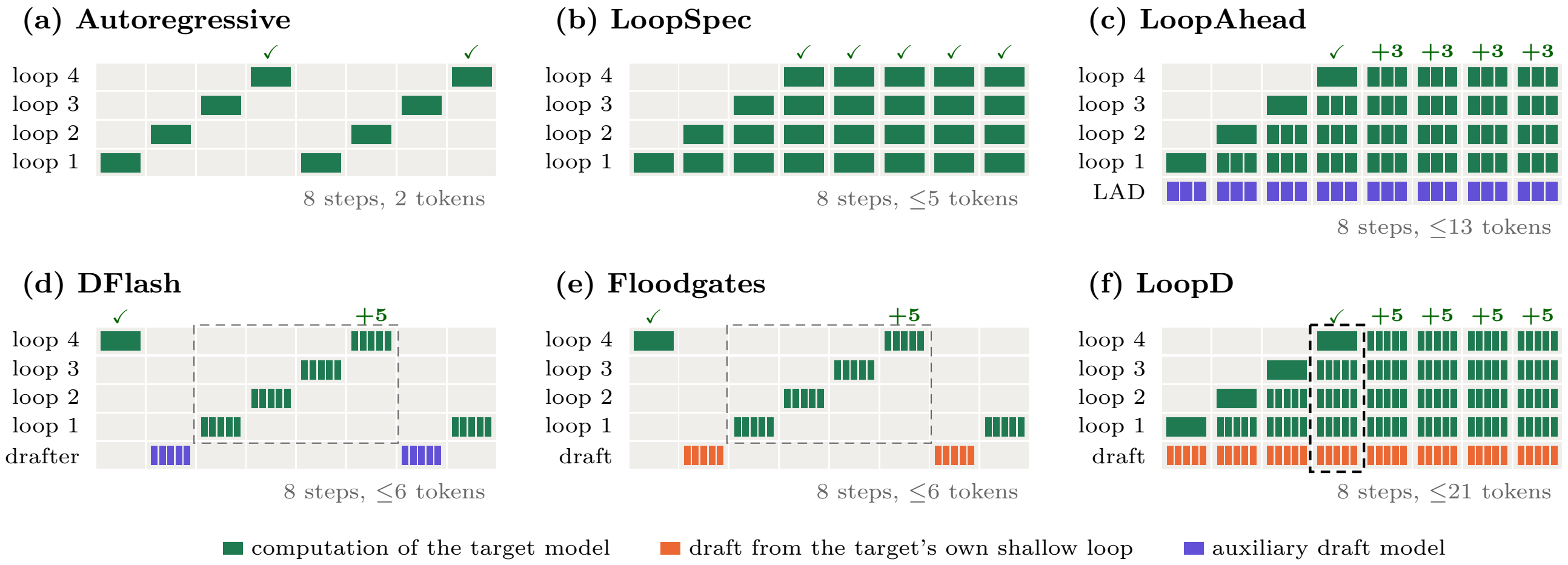

Speculative decoding~\citep{leviathan2023fast,chen2023accelerating} reduces this latency by drafting future tokens cheaply and verifying them in parallel. In looped Transformers, shallow loops can draft for the full-depth model, and drafting at shallow depths can be pipelined with verification at deep depths~\citep{cho2026loopspec}. Existing methods, however, either draft one token per step~\citep{cho2026loopspec}, obtain multiple drafts from additional sources such as an auxiliary network~\citep{liu2026loopahead, zhu2026loopfill}, or draft a block with the target's own shallow loop but alternate drafting with verification ~\citep{suleymanzade2026looped}. Figure~\ref{fig:schedule}(b--e) compares their schedules.

LoopD uses low-rank adaptation (LoRA)~\citep{hu2021lora} to turn one shallow loop of the target model into a diffusion drafter, in the spirit of Uno~\citep{sahoo2026unlocking}: $k$ mask tokens appended after the latest token pass through this loop and are denoised into $k$ draft tokens in a single step. This drafting adds little latency: the mask tokens are processed in the step that already advances earlier tokens through deeper loops (Figure~\ref{fig:schedule}f), and since decoding is memory-bandwidth-bound, a step costs about the same with a few extra tokens. The full-depth model then verifies the drafts together and keeps those that match its own predictions, so a single pass through the $R$ loops can commit several tokens without changing the output of greedy decoding. For drafts that are rejected, LoopD builds on the token-tree scheduler of LoopAhead~\citep{liu2026loopahead}, which continues decoding from early-exit predictions without restarting the pipeline.

\section{Method}

\paragraph{Diffusion-augmented looped model.} Following Uno~\citep{sahoo2026unlocking}, we augment the looped model with lightweight diffusion weights while keeping its autoregressive weights frozen, so the autoregressive distribution of the target model is unchanged. The diffusion weights consist of a learned mask embedding and LoRA adapters on the attention and MLP projections of the shared stack, and they are active only at mask positions. To draft, we append a block of $k$ mask tokens after the latest token and pass them through a single shallow loop: the mask tokens attend causally to the prefix at the first recurrent depth and bidirectionally to each other, so one denoising step predicts the whole block in parallel. We train the diffusion weights by diffusion distillation~\citep{sahoo2026unlocking,loopuno}. The frozen full-depth model on the clean sequence serves as the teacher, and the shallow loop with diffusion weights on blocks replaced by mask tokens serves as the student. For the $i$-th mask token of a block, let $p_i$ and $q_i$ denote the next-token distributions of the teacher and the student at that position, and let $\hat{y}_i=\arg\max_y p_i(y)$ be the teacher's greedy token. The loss sums the total-variation distance, the Kullback--Leibler (KL) divergence and the cross-entropy to $\hat{y}_i$, averaged over the block:
\begin{equation}
\mathcal{L}=\frac{1}{k}\sum_{i=1}^{k}\Big[\,\lVert p_i-q_i\rVert_1+\lambda_{\mathrm{KL}}\,\mathrm{KL}\big(p_i\,\Vert\,q_i\big)-\lambda_{\mathrm{CE}}\log q_i(\hat{y}_i)\Big].
\label{eq:loss}
\end{equation}
The first term equals twice the total-variation distance between $p_i$ and $q_i$, whose complement is the acceptance probability under lossless verification~\citep{leviathan2023fast}; the KL and cross-entropy terms sharpen agreement with the greedy target.

\paragraph{Self-speculative decoding.} The same model then serves as both drafter and verifier. The shallow loop with diffusion weights drafts a block of tokens, and the autoregressive weights advance each drafted token through all $R$ loops as an ordinary token. The full-depth model keeps the longest prefix of drafts that matches its own greedy predictions and appends its own prediction at the first mismatch, so a single pass through the $R$ loops can commit several tokens. Since decoding is memory-bandwidth-bound, verifying a block costs about as much as advancing a single token. Because the verifier is the unchanged autoregressive model and its kernels compute every token independently, the committed tokens are bitwise identical to those of greedy autoregressive decoding.

\paragraph{Hiding drafting in the pipeline.} Drafting and verifying in turn would still spend a sequential step on every draft. Our drafter reads only the key--value cache of the first loop and therefore does not wait for earlier tokens to finish verification. We thus issue the mask tokens in the same forward step that runs the latest token's first loop and advances earlier tokens through deeper loops (Figure~\ref{fig:schedule}f), so drafting costs no sequential step. We follow the token-tree scheduler in LoopAhead~\citep{liu2026loopahead}, replacing its auxiliary draft model with diffusion drafting. As in LoopAhead, early-exit predictions from shallow loops remain as fallback branches, so a rejected draft can often be replaced by a partly computed alternative and does not stall the pipeline. If every draft is accepted, each step commits $k$ tokens, and the number of sequential steps per token falls by up to a factor of $R\cdot k$.

\section{Experiments}

\paragraph{Training setup.} We train the diffusion weights of Ouro-1.4B~\citep{zhu2025scaling} ($R{=}4$) on 24{,}080 sequences built from prompts in UltraChat~\citep{ding2023enhancing}, the training splits of GSM8K~\citep{cobbe2021training} and MATH~\citep{hendrycks2021measuring}, Magicoder OSS-Instruct~\citep{wei2024magicoder} and CodeAlpaca~\citep{chaudhary2023code}. Ouro-1.4B answers every prompt with greedy decoding, with at most 4{,}096 new tokens, and its responses serve as training sequences. We use LoRA adapters of rank 64 and train them for three epochs with $\lambda_{\mathrm{KL}}{=}\lambda_{\mathrm{CE}}{=}0.1$ in Eq.~\eqref{eq:loss}.

\paragraph{Inference setup.} We evaluate under greedy decoding at batch size 1 on one A100-SXM4-80GB, using LoopAhead's inputs and stopping criteria on GSM8K, MATH500~\citep{hendrycks2021measuring,lightman2024let}, HumanEval~\citep{chen2021evaluating}, MBPP~\citep{austin2021program} and BBH~\citep{suzgun2023challenging}. LoopD drafts $k{=}3$ tokens per block and runs on LoopAhead's Triton and CUDA-graph engine, with the low-rank adapters fused into the split-K linear kernel. DFlash~\citep{chen2026dflash}, LoopSpec and LoopAhead were re-run with their official scripts on the same GPU type and normalized by their own autoregressive baselines.

\begin{table}[t]
\centering
\small
\caption{Decoding speedup over autoregressive decoding on Ouro-1.4B (greedy decoding, batch size 1). All methods are lossless: our outputs match autoregressive decoding exactly on all benchmarks.}
\label{tab:main}
\begin{tabular}{lccccc}
\toprule
Method & GSM8K & MATH500 & HumanEval & MBPP & BBH \\
\midrule
DFlash~\citep{chen2026dflash} & 2.19$\times$ & 2.35$\times$ & 1.29$\times$ & 1.64$\times$ & 3.21$\times$ \\
LoopSpec~\citep{cho2026loopspec}   & 2.93$\times$ & 2.74$\times$ & 3.28$\times$ & 2.98$\times$ & 2.73$\times$ \\
LoopAhead~\citep{liu2026loopahead} & 3.95$\times$ & 3.19$\times$ & 3.75$\times$ & 3.74$\times$ & 3.64$\times$ \\
\textbf{LoopD}              & \textbf{4.22$\times$} & \textbf{3.54$\times$} & \textbf{5.76$\times$} & \textbf{4.36$\times$} & \textbf{3.88$\times$} \\
\bottomrule
\end{tabular}
\end{table}

\paragraph{Results.} LoopD is the fastest on every benchmark (Table~\ref{tab:main}), with the largest margin on HumanEval (5.76$\times$ vs.\ 3.75$\times$ for LoopAhead), where long, predictable spans favor block drafts. Because LoopAhead uses the same tree scheduler, this comparison largely isolates the drafter. DFlash trails even LoopSpec except on BBH, likely because its drafts condition on full-depth features and therefore cannot overlap with verification across depths. It also reduces the number of sequential recurrence steps per token by 6.2--8.7$\times$, more than half of the $R\cdot k{=}12\times$ bound.

\paragraph{Effect of the schedule.} To isolate the effect of scheduling, we fix the drafter and vary only how drafting and verification are interleaved. Drafting and verifying in turn yields 2.3--2.8$\times$. Pipelining four blocks across the four depths, so that each step advances every block by one loop, raises this to 2.8--4.8$\times$, and the token-tree scheduler reaches 3.5--5.8$\times$. The tree outperforms the plain pipeline because of its fallback branches: when a draft is rejected, the pipeline must discard all work that depends on the rejected token, whereas the tree can often continue from an early-exit branch.

\section{Related work}

\textbf{Parallel drafters} for standard Transformers predict a block of tokens per forward pass, either with a small drafter conditioned on target features (DFlash~\citep{chen2026dflash}, DSpark~\citep{cheng2026dspark}, DFly2~\citep{liu2026dfly2}, D-Loop~\citep{chen2026d}) or by adapting the target itself (Uno~\citep{sahoo2026unlocking}, Packed-SS~\citep{chen2026one}); LoopUno~\citep{loopuno} applies the latter to looped models but drafts through all loops. \textbf{Decoding looped Transformers}: the parallel sampler of \citet{geiping2025efficient} refines a window of tokens jointly but is not lossless; LoopSpec, LoopAhead and LoopFill draft from early loops and pipeline across depths; Floodgates drafts mask blocks from a LoRA-adapted shallow loop conditioned on the deep prefix cache. \textbf{Reducing per-loop cost}: FlashLoop~\citep{yang2026flashloop} removes redundant computation and KV-cache memory of each loop without training, through token-sparse updates, sparse attention and KV-residual quantization. It is complementary to our method, but preserves task accuracy, not bitwise outputs. 

\textbf{Our contribution} connects the first two lines of work. Like Uno and Floodgates, we draft a block with the target's own weights. Moreover, our drafter conditions only on the first-loop cache, so our drafting joins the cross-depth pipeline. The method thus needs neither an auxiliary draft model nor a sequential drafting step, and its outputs remain bitwise identical to those of greedy autoregressive decoding.

\bibliography{refs}

@article{chen2023accelerating,
  title={Accelerating large language model decoding with speculative sampling},
  author={Chen, Charlie and Borgeaud, Sebastian and Irving, Geoffrey and Lespiau, Jean-Baptiste and Sifre, Laurent and Jumper, John},
  journal={arXiv preprint arXiv:2302.01318},
  year={2023}
}

@article{chen2026dflash,
  title={Dflash: Block diffusion for flash speculative decoding},
  author={Chen, Jian and Liang, Yesheng and Liu, Zhijian},
  journal={arXiv preprint arXiv:2602.06036},
  year={2026}
}

@article{chen2026d,
  title={D-Loop: Looped diffusion drafting for speculative decoding},
  author={Chen, Kecheng and He, Yuyang and Gong, Cheng and Liu, Hui and Long, Guoping and Li, Jiajun and Wu, Shi and Zhang, Suiyun and Li, Haoliang and Liu, Ziru and others},
  journal={arXiv preprint arXiv:2610.06011},
  year={2026}
}

@article{chen2026one,
  title={One Call Ahead: Packed Self-Speculative Decoding with Diffusion Drafting},
  author={Chen, Yuxiao and Cai, Changxiao},
  journal={arXiv preprint arXiv:2610.33379},
  year={2026}
}

@article{cheng2026dspark,
  title={DSpark: Confidence-Scheduled Speculative Decoding with Semi-Autoregressive Generation},
  author={Cheng, Xin and Yu, Xingkai and Shao, Chenze and Li, Jiashi and Xiong, Yunfan and Qian, Yi and Zhu, Jiaqi and Ma, Shirong and Zhang, Xiaokang and Ye, Jiasheng and others},
  journal={arXiv preprint arXiv:2607.05147},
  year={2026}
}

@article{cho2026loopspec,
  title={LoopSpec: Pipelined self-speculative decoding for looped transformers},
  author={Cho, SangLyul and Cui, Langqing and Kim, Sehoon and Han, Dongsu and Han, Insu},
  journal={arXiv preprint arXiv:2609.17184},
  year={2026}
}

@article{geiping2026scaling,
  title={Scaling up test-time compute with latent reasoning: A recurrent depth approach},
  author={Geiping, Jonas and McLeish, Sean and Jain, Neel and Kirchenbauer, John and Singh, Siddharth and Bartoldson, Brian and Kailkhura, Bhavya and Bhatele, Abhinav and Goldstein, Tom},
  journal={Advances in Neural Information Processing Systems},
  volume={38},
  pages={41340--41391},
  year={2026}
}

@article{geiping2025efficient,
  title={Efficient parallel samplers for recurrent-depth models and their connection to diffusion language models},
  author={Geiping, Jonas and Yang, Xinyu and Su, Guinan},
  journal={arXiv preprint arXiv:2510.14961},
  year={2025}
}

@article{hu2021lora,
  title={Lora: Low-rank adaptation of large language models},
  author={Hu, Edward J and Shen, Yelong and Wallis, Phillip and Allen-Zhu, Zeyuan and Li, Yuanzhi and Wang, Shean and Wang, Lu and Chen, Weizhu},
  journal={arXiv preprint arXiv:2106.09685},
  year={2021}
}

@inproceedings{leviathan2023fast,
  title={Fast inference from transformers via speculative decoding},
  author={Leviathan, Yaniv and Kalman, Matan and Matias, Yossi},
  booktitle={International conference on machine learning},
  pages={19274--19286},
  year={2023},
  organization={PMLR}
}

@article{liu2026dfly2,
  title={DFly2: Turbocharging Long-Context Speculative Decoding by Sharing the Target's Sparsity},
  author={Liu, Hong and Cen, Rui and Shi, Junhan and Niu, Lin and Fan, Runzhi and Zhou, Zhaojing and Lei, Haodi and Zhang, Jiebin and Yang, Saiyong and Zheng, Junqiang and others},
  journal={arXiv preprint arXiv:2611.34776},
  year={2026}
}

@article{liu2026loopahead,
  title={LoopAhead: Speculating Ahead for Faster Decoding in Looped Language Models},
  author={Liu, Zixuan and Xue, Nan and Bao, Rui and Xu, Yuhang and Cao, Xiaofeng and Yao, Jiangchao and Chen, Zhiyong},
  journal={arXiv preprint arXiv:2610.21594},
  year={2026}
}

@article{sahoo2026unlocking,
  title={Unlocking lossless speedups in LLMs via discrete diffusion},
  author={Sahoo, Subham Sekhar and Chen, Lingjie and Pham, Khiem and Geuter, Jonathan and Dwivedi, Chaitanya and Pimpalkhute, Varad and Akhauri, Yash and Moreno, Alexander and Yurochkin, Mikhail and Wang, Zhenting and others},
  journal={arXiv preprint arXiv:2609.04010},
  year={2026}
}

@article{suleymanzade2026looped,
  title={Looped Models are Fast Multi-Token Predictors},
  author={Suleymanzade, Ayhan and McLeish, Sean and Kim, Sehoon and Kim, Jinwoo and Bosselut, Antoine},
  journal={arXiv preprint arXiv:2611.33896},
  year={2026}
}

@article{zhu2025scaling,
  title={Scaling latent reasoning via looped language models},
  author={Zhu, Rui-Jie and Wang, Zixuan and Hua, Kai and Zhang, Tianyu and Li, Ziniu and Que, Haoran and Wei, Boyi and Wen, Zixin and Yin, Fan and Xing, He and others},
  journal={arXiv preprint arXiv:2510.25741},
  year={2025}
}

@article{zhu2026loopfill,
  title={LoopFill: Pipelined Multi-Token Speculative Decoding for Looped Transformers},
  author={Zhu, Siqi and Huang, Suozhi and Zhao, Yi and You, Jiaxuan},
  journal={arXiv preprint arXiv:2611.19649},
  year={2026}
}

@article{yang2026flashloop,
  title={FlashLoop: Fast and memory-efficient looped transformers via lazy updates},
  author={Yang, Wanqi and Liu, Shiwei},
  journal={arXiv preprint arXiv:2609.29812},
  year={2026}
}

@misc{loopuno,
  title  = {{LoopUno}: Turning Agentic Looped {LLMs} into Diffusion {LLMs} in One Hour},
  author = {Yu, Longxuan and Xiong, Siheng and Ver Steeg, Greg},
  year   = {2026},
  howpublished = {\url{https://fengsxy.github.io/LoopUno/}},
  note   = {Blog post}
}

@article{cobbe2021training,
  title={Training verifiers to solve math word problems},
  author={Cobbe, Karl and Kosaraju, Vineet and Bavarian, Mohammad and Chen, Mark and Jun, Heewoo and Kaiser, Lukasz and Plappert, Matthias and Tworek, Jerry and Hilton, Jacob and Nakano, Reiichiro and others},
  journal={arXiv preprint arXiv:2110.14168},
  year={2021}
}

@article{hendrycks2021measuring,
  title={Measuring mathematical problem solving with the math dataset},
  author={Hendrycks, Dan and Burns, Collin and Kadavath, Saurav and Arora, Akul and Basart, Steven and Tang, Eric and Song, Dawn and Steinhardt, Jacob},
  journal={arXiv preprint arXiv:2103.03874},
  year={2021}
}

@inproceedings{lightman2024let,
  title={Let's verify step by step},
  author={Lightman, Hunter and Kosaraju, Vineet and Burda, Yuri and Edwards, Harrison and Baker, Bowen and Lee, Teddy and Leike, Jan and Schulman, John and Sutskever, Ilya and Cobbe, Karl},
  booktitle={International Conference on Learning Representations},
  volume={2024},
  pages={39578--39601},
  year={2024}
}

@article{chen2021evaluating,
  title={Evaluating large language models trained on code},
  author={Chen, Mark and Tworek, Jerry and Jun, Heewoo and Yuan, Qiming and Pinto, Henrique Ponde De Oliveira and Kaplan, Jared and Edwards, Harri and Burda, Yuri and Joseph, Nicholas and Brockman, Greg and others},
  journal={arXiv preprint arXiv:2107.03374},
  year={2021}
}

@article{austin2021program,
  title={Program synthesis with large language models},
  author={Austin, Jacob and Odena, Augustus and Nye, Maxwell and Bosma, Maarten and Michalewski, Henryk and Dohan, David and Jiang, Ellen and Cai, Carrie and Terry, Michael and Le, Quoc and others},
  journal={arXiv preprint arXiv:2108.07732},
  year={2021}
}

@inproceedings{suzgun2023challenging,
  title={Challenging big-bench tasks and whether chain-of-thought can solve them},
  author={Suzgun, Mirac and Scales, Nathan and Sch{\"a}rli, Nathanael and Gehrmann, Sebastian and Tay, Yi and Chung, Hyung Won and Chowdhery, Aakanksha and Le, Quoc and Chi, Ed H and Zhou, Denny and others},
  booktitle={Findings of the Association for Computational Linguistics: ACL 2023},
  pages={13003--13051},
  year={2023}
}

@inproceedings{ding2023enhancing,
  title={Enhancing chat language models by scaling high-quality instructional conversations},
  author={Ding, Ning and Chen, Yulin and Xu, Bokai and Qin, Yujia and Hu, Shengding and Liu, Zhiyuan and Sun, Maosong and Zhou, Bowen},
  booktitle={Proceedings of the 2023 Conference on Empirical Methods in Natural Language Processing},
  pages={3029--3051},
  year={2023}
}

@article{wei2024magicoder,
  title={Magicoder: Empowering code generation with oss-instruct, 2024},
  author={Wei, Yuxiang and Wang, Zhe and Liu, Jiawei and Ding, Yifeng and Zhang, Lingming},
  journal={URL https://arxiv. org/abs/2312.02120},
  year={2024}
}

@misc{chaudhary2023code,
  title={Code alpaca: An instruction-following llama model for code generation},
  author={Chaudhary, Sahil},
  year={2023}
}

@misc{depthbench2026,
  title         = {{DepthBench}: Measuring How Residual Connections Enable More Computational Depth},
  author        = {Wang, Keyu and Huang, Yangyi and Kang, Jiale and Gonz{\'a}lez-Mart{\'\i}nez, David and Liu, Weiyang and Liu, Shiwei},
  year          = {2026},
  eprint        = {2609.32534},
  archivePrefix = {arXiv},
  url           = {https://arxiv.org/abs/2609.32534}
}

@article{sun2026curse,
  title={The curse of depth in large language models},
  author={Sun, Wenfang and Song, Xinyuan and Li, Pengxiang and Yin, Lu and Zheng, Yefeng and Liu, Shiwei},
  journal={Advances in Neural Information Processing Systems},
  volume={38},
  pages={163104--163136},
  year={2026}
}

@article{he2026looping,
  title={Looping Beyond Twice: A Scalable Recipe for Looped Mixture-of-Experts},
  author={He, Di and Li, Pengxiang and Chang, Da and Meng, Qingyan and Yin, Lu and Liu, Shiwei},
  journal={arXiv preprint arXiv:2610.01153},
  year={2026}
}

\end{document}